\documentclass[a4paper,twoside]{article}

\usepackage{epsfig}
\usepackage{graphicx}
\usepackage{subcaption}
\usepackage{calc}
\usepackage{amssymb}
\usepackage{amstext}
\usepackage{amsmath}
\usepackage{amsthm}
\usepackage{multicol}
\usepackage{pslatex}
\usepackage{apalike}
\usepackage{algorithm2e}
\usepackage[bottom]{footmisc}
\usepackage{url}
\usepackage{rotating}
\usepackage{multirow}
\usepackage[dvipsnames,table]{xcolor}
\usepackage{booktabs}
\usepackage[most]{tcolorbox}

\newcommand{\first}[1]{\cellcolor[HTML]{63C07A}#1}
\newcommand{\second}[1]{\cellcolor[HTML]{BDDC8E}#1}
\newcommand{\third}[1]{\cellcolor[HTML]{EBE7A0}#1}

\definecolor{firstColor}{HTML}{63C07A}
\definecolor{secondColor}{HTML}{BDDC8E}
\definecolor{thirdColor}{HTML}{EBE7A0}

\newcommand{\First}[1]{\colorbox{firstColor}{#1}}
\newcommand{\Second}[1]{\colorbox{secondColor}{#1}}
\newcommand{\Third}[1]{\colorbox{thirdColor}{#1}}

\newif\ifrevision
\revisiontrue

\definecolor{revisiongreen}{RGB}{0,105,55}

\usepackage{SCITEPRESS}

\begin{document}

\title{Where Is the Bird? A Benchmark for Camouflaged Bird Detection in Ecological Conservation}

\author{\authorname{Henry O. Velesaca\sup{1,2}\orcidAuthor{0000-0003-0266-2465}, Luigi Miranda\sup{1}\orcidAuthor{0009-0003-9227-3590}, and Angel D. Sappa\sup{1,3}\orcidAuthor{0000-0003-2468-0031},}
\affiliation{\sup{1}Escuela Superior Polit\'ecnica del Litoral, ESPOL, Campus Gustavo Galindo Km. 30.5 V\'ia Perimetral, Guayaquil, Ecuador}
\affiliation{\sup{2} Software Engineering Department, Research Center for Information and Communication Technologies (CITIC-UGR), University of Granada, 18071, Granada, Spain}
\affiliation{\sup{3} Computer Vision Center, 08193-Bellaterra, Barcelona, Spain}\email{\{hvelesac, luidamir\}@espol.edu.ec, hvelesaca@correo.ugr.es, sappa@ieee.org}
}


\abstract{
Camouflaged Object Detection (COD) aims to segment objects that blend into their surroundings. Bird-focused benchmarks complement general-purpose COD datasets by enabling a closer examination of segmentation errors in structures such as tails, legs, and beaks.
We introduce Camo-Birds, a benchmark for camouflaged bird detection derived from the Caltech-UCSD Birds-200-2011 (CUB-200-2011) dataset. Images are selected automatically using the perceptually validated camouflage score proposed by Lamdouar et al. This score combines reconstruction fidelity, which assesses how well the bird can be reconstructed from its surrounding background, with boundary visibility, which assesses how detectable its contour is. Applying a combined-score threshold of 0.75 yields 1,062 images with pixel-level masks. We evaluate fourteen segmentation methods using seven standard metrics to characterise their performance on this bird-focused benchmark. Camo-Birds is publicly available on GitHub: \url{https://cod-espol.github.io/Camo-Birds/}.
}

\onecolumn
\maketitle
\normalsize
\setcounter{footnote}{0}
\vfill

\section{\uppercase{Introduction}}
Biodiversity monitoring increasingly relies on images from camera traps, drones, and citizen-science platforms, with birds serving as important indicators for ecological conservation. However, many species exhibit cryptic plumage that blends with bark, foliage, soil, or rocks, making them difficult to detect visually and automatically. Under these conditions, segmentation must rely on cues beyond local colour and contrast.

Camouflaged Object Detection (COD) addresses this challenge by generating pixel-level masks of objects that closely resemble their surroundings. The release of CAMO \cite{ltnghia-CVIU2019,Jinnan-IEEEAccess2021} and COD10K \cite{fan2020camouflaged,fan2021concealed} has driven the development of numerous architectures, initially based on convolutional backbones and more recently on vision transformers. Recent studies have also explored cross-spectral datasets and models for specific applications, including pedestrian detection and ecological conservation \cite{velesaca2026camo,velesaca2026avnet}. While general-purpose COD datasets cover diverse objects and scenes, a bird-focused benchmark enables targeted evaluation of challenging anatomical structures, such as thin legs, beaks, long tails, and feathers, without mixing heterogeneous object categories.

Fine-grained bird datasets provide a suitable starting point for this task. In particular, Caltech-UCSD Birds-200-2011 (CUB-200-2011) \cite{wah2011caltech} contains 11,788 images across 200 species with segmentation masks. However, it was designed for classification rather than camouflage analysis and lacks an explicit camouflage-based selection criterion. A quantitative selection strategy is therefore required to identify images suitable for this task.

To address this gap, we introduce Camo-Birds, a camouflaged bird detection benchmark derived from CUB-200-2011. Images are selected using the camouflage score proposed by Lamdouar et al. \cite{lamdouar2023making}, avoiding subjective manual screening. Validated against human perception, this score captures two complementary aspects of camouflage: foreground reconstruction from the background (\emph{reconstruction fidelity}) and contour visibility (\emph{boundary visibility}). The resulting numerical criterion provides a reproducible basis for dataset curation, supported by documentation of the scoring implementation, mask processing, and retained image identifiers.

Our contributions are threefold: we introduce Camo-Birds, a benchmark comprising 1,062 camouflaged bird images derived from CUB-200-2011 through an automatic, perceptually grounded camouflage-score filtering process; establish a reproducible score-based curation procedure with an explicit selection threshold and descriptive statistics; and provide a comprehensive evaluation of fourteen segmentation methods using seven standard metrics.





The remainder of this article is organised as follows. Section~\ref{sec:relWork} reviews COD datasets, approaches to camouflage quantification, and the methods considered in this study. Section~\ref{sec:prop} describes dataset construction, camouflage scoring, and the evaluation protocol. Section~\ref{sec:exp} presents the quantitative and qualitative results, and Section~\ref{sec:conclu} concludes the study.

\begin{table*}[!h]
    \centering
    \caption{Comparison of Camo-Birds with COD benchmark datasets.}
    \resizebox{\textwidth}{!}{%
    \begin{tabular}{lccccr}
         \toprule
         Dataset & Source & Year & Scope & Type of images & \# images \\
         \midrule
         Chameleon \cite{skurowski2018animal}
         & - & 2018 & Animal & RGB & 76 \\

         CAMO \cite{ltnghia-CVIU2019,Jinnan-IEEEAccess2021}
         & CVIU & 2019 & Animal \& others & RGB & 1,250 \\

         COD10K \cite{fan2020camouflaged,fan2021concealed}
         & CVPR & 2020 & Animal \& others & RGB & 10,000 \\

         NC4K \cite{yunqiu_cod21}
         & CVPR & 2021 & Animal \& others & RGB & 4,121 \\

         Camo-Birds (Ours)
         & This work
         & --
         & Birds
         & RGB
         & 1,062 \\
         \bottomrule
    \end{tabular}%
    }
    \label{tab:dataset_comparison}
\end{table*}

\section{\uppercase{Related Works}}
\label{sec:relWork}

\subsection{COD Datasets}
Existing COD datasets vary in size, content, and annotation detail. CHAMELEON \cite{skurowski2018animal} contains 76 images of camouflaged animals, while CAMO \cite{ltnghia-CVIU2019,Jinnan-IEEEAccess2021} includes 1,250 images covering natural and artificial camouflage. COD10K \cite{fan2020camouflaged,fan2021concealed}, although it contains 10,000 images, actually expands the scope to 5,066 images with annotations that include instance masks, bounding boxes, and edges; The rest are uncamouflaged images without annotation. NC4K \cite{yunqiu_cod21} provides an additional 4,121 images commonly used for testing in articles or surveys. 
Camo-Birds complements these datasets with a bird-focused subset selected using an explicit camouflage-score threshold. Its contribution is the application of quantitative curation to avian segmentation and the evaluation of existing methods on the resulting subset. Table~\ref{tab:dataset_comparison} summarizes the main characteristics of these benchmarks and places Camo-Birds within the broader COD evaluation landscape.

\subsection{Quantifying Camouflage}
Early computational measures of camouflage relied on hand-crafted measures of colour or texture similarity between an object and its background. Lamdouar et al. \cite{lamdouar2023making} subsequently proposed three perceptually grounded scores: reconstruction fidelity ($S_{Rf}$), boundary visibility ($S_b$), and their linear combination ($S^{cam}_\alpha$). The resulting rankings agree with human judgements. The authors also introduced a differentiable intra-image Fréchet distance as a loss for camouflage synthesis. Whereas the original work used these measures to assess datasets and train generative models, we use $S^{cam}_\alpha$ to select images for dataset curation.


\subsection{COD Methods}
CNN-based approaches typically use a search-and-identify strategy or auxiliary cues to distinguish objects from their surroundings. BASNet \cite{qin2019basnet} introduced boundary-aware residual refinement; SINet-V2 \cite{fan2021concealed} uses texture-enhanced modules and neighbour connection decoders; BGNet \cite{chen2022boundary} uses boundary guidance; and C$^2$F-Net \cite{chen2022camouflaged} uses context-aware cross-level fusion. OCENet \cite{liu2022modeling} models aleatoric uncertainty, DGNet \cite{ji2023deep} uses object gradients as supervision, and HitNet \cite{hu2023high} uses high-resolution iterative feedback. PCNet is evaluated in the context of PlantCamo \cite{yang2024plantcamo}, which focuses on plant camouflage detection.

EAMNet \cite{sun2023edge} introduces an edge-aware mirror network, and CTF-Net \cite{zhang2025effective} combines CNN and Transformer representations. ARNet \cite{wang2025assisted} uses channel information interaction for assisted refinement, while ARNet-v2 \cite{wang2025assistedv2} addresses both camouflaged and salient object detection. CHNet \cite{wang2025efficient} uses channel reconstruction and hybrid attention, and AINet \cite{velesaca2026ainet} integrates Mamba and CBAM for camouflaged object detection. These fourteen methods underpin our evaluation on Camo-Birds.

\begin{figure*}[!th]
    \centering
    \includegraphics[width=1.0\linewidth]{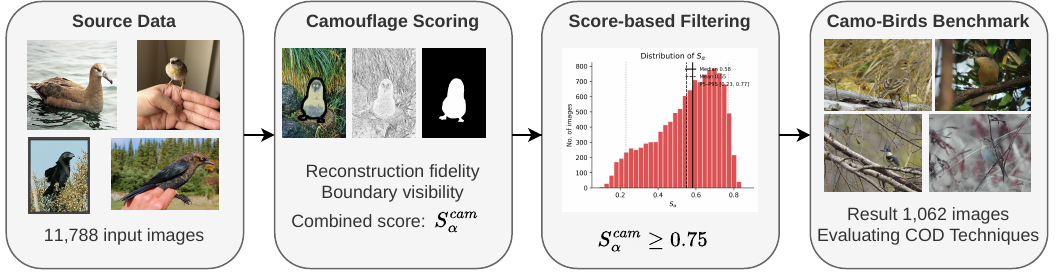}
    \caption{Overall pipeline of the proposed methodology.}
    \label{fig:pipeline}
\end{figure*}

\section{\uppercase{Materials \& Methods}}
\label{sec:prop}

This section describes the source data, the camouflage-based selection procedure, the resulting dataset, and the evaluation protocol. Figure~\ref{fig:pipeline} provides an overview of the methodology.

\subsection{Source Data}
\label{sec:source}

Camo-Birds is derived from CUB-200-2011 \cite{wah2011caltech}, which contains 11,788 images of 200 North American bird species, each with a bounding box and a segmentation mask of the bird. The masks are used as COD ground truth after retaining only the images in which the bird is present (excluding the mask values 102 and 51); the original image and mask sizes are preserved.

\begin{figure*}[!h]
\setlength\tabcolsep{0.75pt}
\centering
\scalebox{1.0}{
\begin{tabular}{cccccc}

\includegraphics[width=.15\textwidth,height=1.9cm]{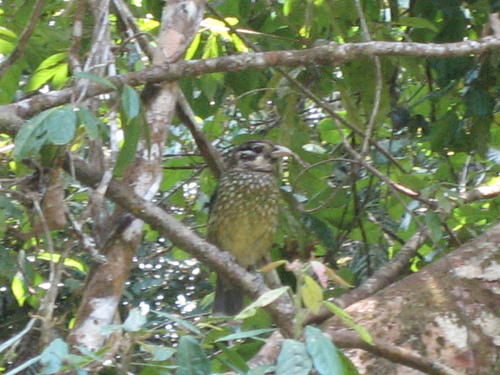}
&
\includegraphics[width=.15\textwidth,height=1.9cm]{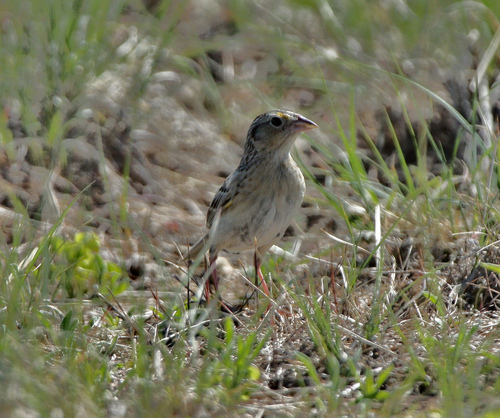}
&
\includegraphics[width=.15\textwidth,height=1.9cm]{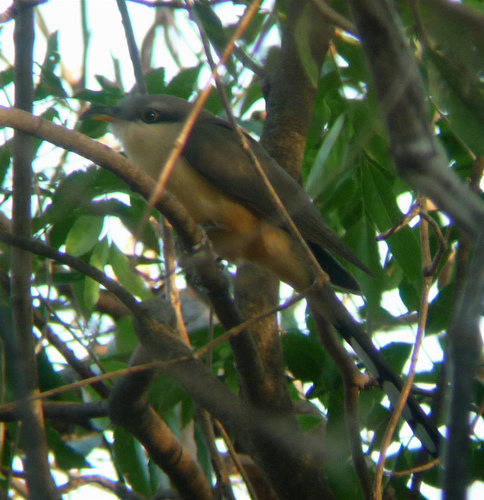}
&
\includegraphics[width=.15\textwidth,height=1.9cm]{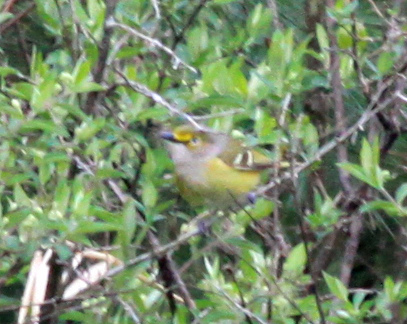}
&
\includegraphics[width=.15\textwidth,height=1.9cm]{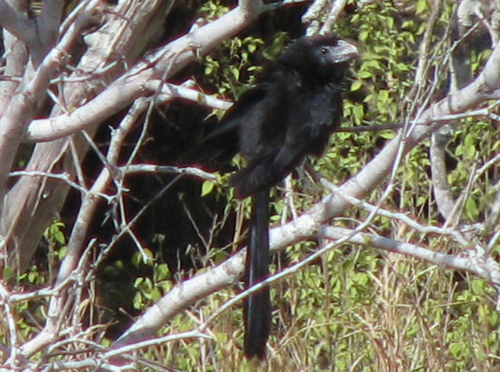} &
\includegraphics[width=.15\textwidth,height=1.9cm]{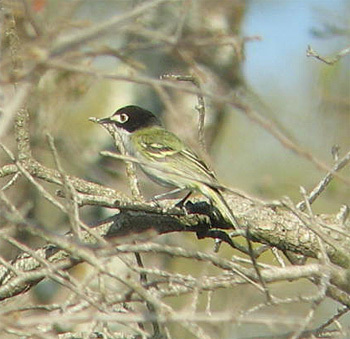}
\\

\includegraphics[width=.15\textwidth,height=1.9cm]{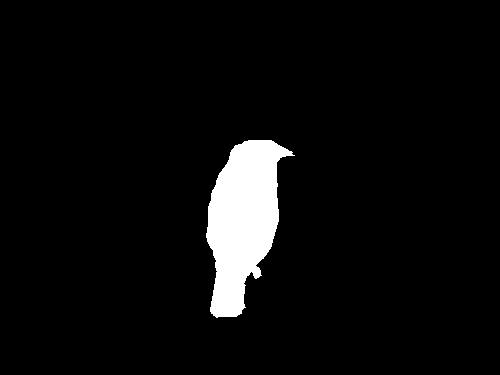}
&
\includegraphics[width=.15\textwidth,height=1.9cm]{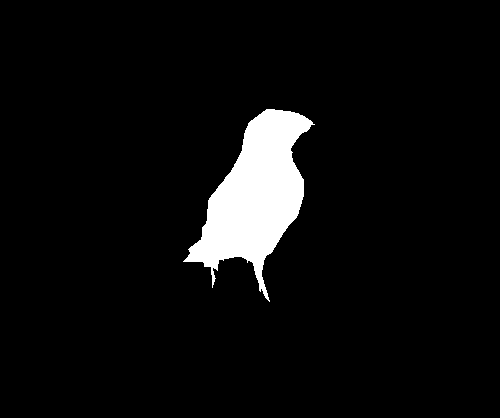}
&
\includegraphics[width=.15\textwidth,height=1.9cm]{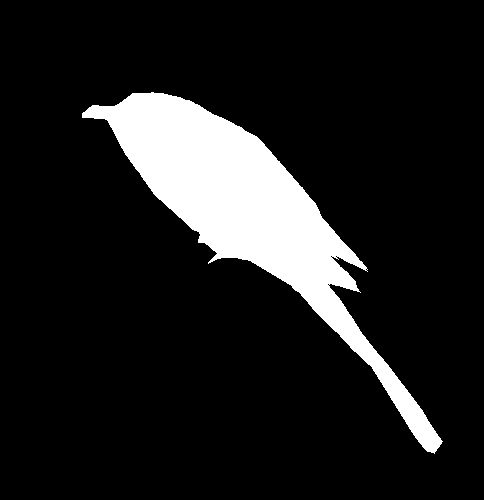}
&
\includegraphics[width=.15\textwidth,height=1.9cm]{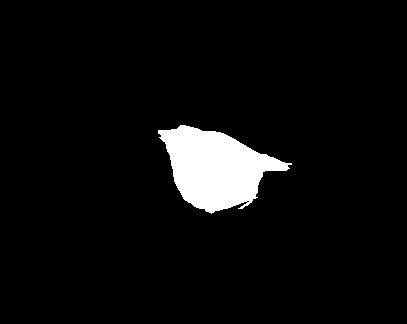}
&
\includegraphics[width=.15\textwidth,height=1.9cm]{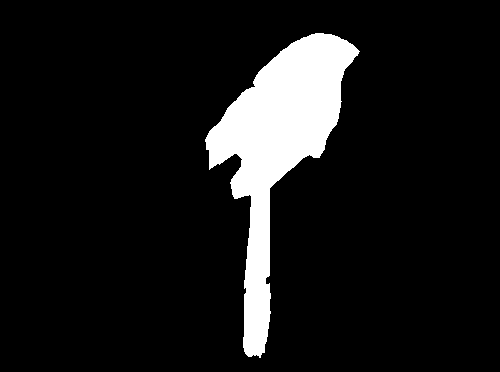} &
\includegraphics[width=.15\textwidth,height=1.9cm]{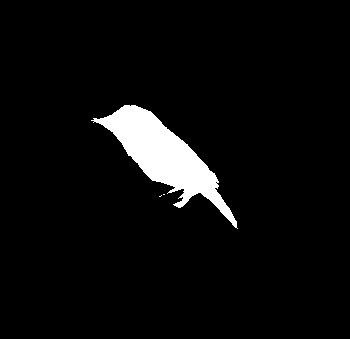}
\\


%

\end{tabular}%
}
\caption[Bird images and segmentation masks]{
Examples of Camo-Birds images and their binary segmentation masks. Row 1 shows RGB images; row 2 shows the corresponding masks. White denotes bird foreground and black denotes background.}
\label{fig:dataset}
\end{figure*}

\subsection{Camouflage Scoring}
\label{sec:score}
We assess camouflage in each image using the method proposed by Lamdouar et al. \cite{lamdouar2023making}, with the parameter settings reported in the original study. The method combines two complementary components: \textit{reconstruction fidelity} and \textit{boundary visibility}.

\textbf{Reconstruction fidelity} measures how well foreground regions can be reconstructed using patches from the surrounding background. Higher values indicate greater visual similarity between foreground and background patches and, therefore, stronger camouflage according to this component.

\textbf{Boundary visibility} assesses how detectable the object contour is from image edges. It compares detected edges with the ground-truth boundary within a region surrounding the mask. The score is defined so that higher values correspond to lower boundary visibility and, consequently, stronger camouflage.

\textbf{Combined score.}
The two components are combined into a single camouflage score using the weighting defined in the original method:

\begin{equation}
S^{cam}_\alpha=(1-\alpha)\,S_{Rf}+\alpha\,S_b,
\qquad \alpha=0.35
\label{eq:camouflage_score}
\end{equation}

Higher combined scores indicate stronger camouflage according to the adopted scoring method.

To construct Camo-Birds, we retain images with a combined camouflage score of $S^{cam}_\alpha \geq 0.75$. This threshold is selected from the score distribution of the candidate images, whose 95th percentile is approximately 0.77 (Table~\ref{tab:camouflage_stats}). We chose the slightly lower value of 0.75 as a simple, explicit criterion for retaining images with high camouflage scores.

This threshold is a dataset-curation choice, not an independently validated boundary of perceptual difficulty. Because the same score is used to select and describe the images, the higher scores observed in Camo-Birds are an expected outcome of filtering. They do not, on their own, demonstrate that the selected images are more difficult for human observers or segmentation models. Figure~\ref{fig:dataset} presents examples of the selected images and their binary segmentation masks. 

\begin{table*}[!h]
    \centering
    \caption[Descriptive camouflage-score statistics]{%
    Reported descriptive statistics of the camouflage scores for CUB-200-2011, CAMO, COD10K, NC4K, and Camo-Birds. The notation is aligned with Section~\ref{sec:score}: $S_{Rf}$ denotes reconstruction fidelity, $S_b$ denotes the boundary component, and $S^{cam}_\alpha$ denotes the combined camouflage score. Std denotes standard deviation, and P$k$ denotes the $k$th percentile.}
    \resizebox{\textwidth}{!}{%
    \begin{tabular}{ll*{9}{r}}
        \toprule
        Dataset & Metric & Mean & Std & Min & P5 & P25 & P50 & P75 & P95 & Max \\
        \midrule

        \multirow{3}{*}{CUB-200-2011}
        & $S_{Rf}$
        & 0.5706 & 0.2472 & 0.0000 & 0.0992 & 0.3988 & 0.6165 & 0.7716 & 0.9004 & 0.9874 \\
        & $S_b$
        & 0.5134 & 0.0616 & 0.2356 & 0.4023 & 0.4812 & 0.5182 & 0.5467 & 0.6259 & 0.6757 \\
        & $S^{cam}_\alpha$
        & 0.5506 & 0.1664 & 0.0900 & 0.2315 & 0.4371 & 0.5823 & 0.6860 & 0.7696 & 0.8660 \\
        \midrule

        \multirow{3}{*}{CAMO}
        & $S_{Rf}$
        & 0.7424 & 0.1948 & 0.0000 & 0.4021 & 0.6253 & 0.7823 & 0.8936 & 0.9793 & 0.9962 \\
        & $S_b$
        & 0.5353 & 0.0628 & 0.3212 & 0.4453 & 0.4974 & 0.5219 & 0.5681 & 0.6588 & 0.6759 \\
        & $S^{cam}_\alpha$
        & 0.6699 & 0.1273 & 0.1446 & 0.4496 & 0.5948 & 0.6918 & 0.7674 & 0.8262 & 0.8808 \\
        \midrule

        \multirow{3}{*}{COD10K}
        & $S_{Rf}$
        & 0.7506 & 0.1730 & 0.0000 & 0.4280 & 0.6551 & 0.7822 & 0.8833 & 0.9637 & 0.9976 \\
        & $S_b$
        & 0.5582 & 0.0689 & 0.2833 & 0.4601 & 0.5088 & 0.5432 & 0.6209 & 0.6678 & 0.8407 \\
        & $S^{cam}_\alpha$
        & 0.6833 & 0.1135 & 0.1173 & 0.4726 & 0.6199 & 0.7040 & 0.7699 & 0.8239 & 0.8779 \\
        \midrule

        \multirow{3}{*}{NC4K}
        & $S_{Rf}$
        & 0.7312 & 0.1778 & 0.0002 & 0.3855 & 0.6296 & 0.7611 & 0.8719 & 0.9580 & 0.9943 \\
        & $S_b$
        & 0.5411 & 0.0624 & 0.2896 & 0.4533 & 0.5008 & 0.5270 & 0.5746 & 0.6606 & 0.7048 \\
        & $S^{cam}_\alpha$
        & 0.6647 & 0.1166 & 0.1484 & 0.4436 & 0.5992 & 0.6837 & 0.7535 & 0.8151 & 0.8767 \\
        \midrule

        \multirow{3}{*}{Camo-Birds}
        & $S_{Rf}$
        & 0.9031 & 0.0336 & 0.8015 & 0.8491 & 0.8799 & 0.9028 & 0.9255 & 0.9606 & 0.9874 \\
        & $S_b$
        & 0.5393 & 0.0460 & 0.3814 & 0.4708 & 0.5120 & 0.5357 & 0.5603 & 0.6427 & 0.6730 \\
        & $S^{cam}_\alpha$
        & 0.7757 & 0.0187 & 0.7500 & 0.7520 & 0.7608 & 0.7718 & 0.7878 & 0.8115 & 0.8660 \\
        \bottomrule
    \end{tabular}%
    }
    \label{tab:camouflage_stats}
\end{table*}

\subsection{Dataset Statistics}

The filtering procedure retains 1,062 images. As shown in Table~\ref{tab:camouflage_stats}, the selected subset has a mean combined camouflage score of 0.7757, a standard deviation of 0.0187, and a median of 0.7718, with values ranging from 0.7500 to 0.8660. By comparison, the source distribution has a mean of 0.5506 and a median of 0.5823. 

\begin{figure}[!h]
    \centering
    \includegraphics[width=1.0\linewidth]{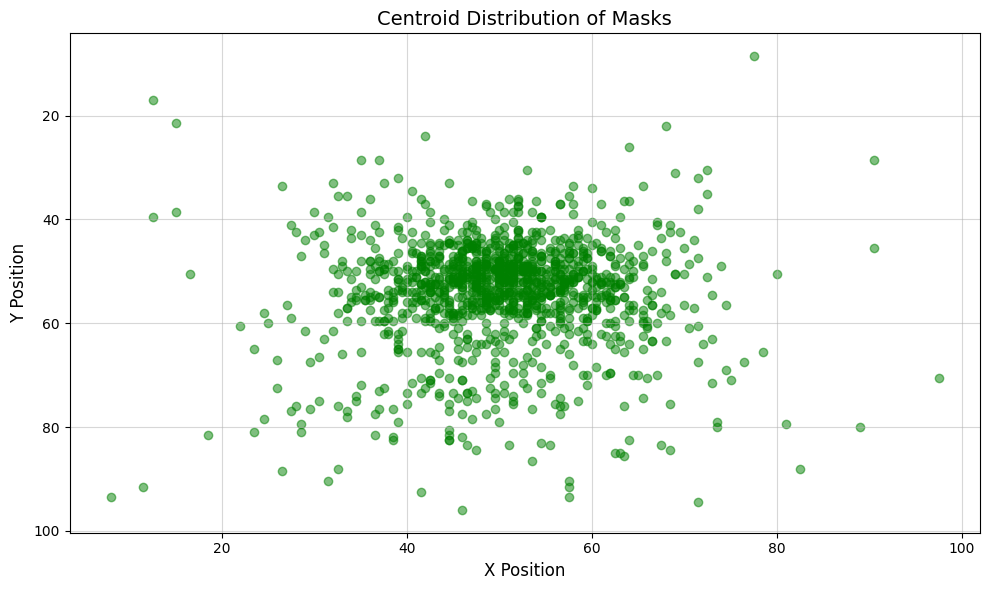}
    \caption{Spatial distribution of mask centroids in the Camo-Birds dataset. Each point denotes the normalized $(X,Y)$ centroid coordinates of a segmented mask within its corresponding image.}
    \label{fig:stat1}
\end{figure}

The two score components further characterize the selected images. Mean reconstruction fidelity increases from 0.5706 in the processed source data to 0.9031 in Camo-Birds, while the mean boundary score increases from 0.5134 to 0.5393. These differences describe the effect of filtering but do not independently establish perceptual or segmentation difficulty. Another characteristic of the dataset is its spatial distribution: the mask centroids are predominantly concentrated near the image center (Figure~\ref{fig:stat1}).






\subsection{Evaluated Methods and Protocol}

We evaluate fourteen segmentation methods: BASNet, SINet-V2, BGNet, C$^2$F-Net, OCENet, DGNet, HitNet, PCNet, EAMNet, CTF-Net, ARNet, CHNet, ARNet-v2, and AINet. All methods use the same dataset split, comprising 848 training images, 107 validation images, and 107 test images. Each model is initialized with the weights released by its authors and fine-tuned on the Camo-Birds training split using its official implementation and default hyperparameters. Table~\ref{tab:networks_eval} summarizes the input resolutions and backbones.
Also, all experiments are conducted on an NVIDIA GeForce RTX 4090 GPU.

\begin{table*}[!h]
    \centering
    \caption[Characteristics of evaluated segmentation methods]{%
    Documented characteristics of the evaluated COD methods.}
    \begin{tabular}{l|cccl}
        \toprule
        Technique
        & Source 
        & Source Type
        & Image Size (px)
        & Backbone \\
        \midrule

        BASNet \cite{qin2019basnet}
        & CVPR-19 & Conference & $256 \times 256$ & ResNet-34 \\

        SINet-v2 \cite{fan2021concealed}
        & TPAMI-21 & Journal & $352 \times 352$ & Res2Net-50 \\

        C$^2$F-Net \cite{chen2022camouflaged}
        & IJCAI-21
        & Conference
        & $352 \times 352$
        & Res2Net-50 \\
        
        BGNet \cite{sun2022bgnet}
        & IJCAI-22
        & Conference
        & $416 \times 416$ & Res2Net-50 \\

        OCENet \cite{liu2022modeling}
        & WACV-22 & Conference & $352 \times 352$ & ResNet-50 \\

        DGNet \cite{ji2023deep}
        & MIR-23 & Journal & $352 \times 352$ & EfficientNet \\

        HitNet \cite{hu2023high}
        & AAAI-23 & Conference & $352 \times 352$ & PVTv2-B2 \\

        EAMNet \cite{sun2023edge}
        & ICME-23
        & Conference
        & $352 \times 352$
        & Res2Net-50 \\

        ARNet \cite{wang2025assisted}
        & ICMR-25 & Conference & $416 \times 416$ & SMT-B \\

        ARNet-v2 \cite{wang2025assistedv2}
        & arXiv-25 & Preprint & $416 \times 416$ & SMT-T \\

        CHNet \cite{wang2025efficient}
        & ICMR-25 & Conference & $416 \times 416$ & SMT-T \\

        CTF-Net \cite{zhang2025effective}
        & CVIU-25 & Journal & $384 \times 384$ & PVTv2-B2 \\

        PCNet \cite{yang2024plantcamo}
        & CAAI AIR-25
        & Journal
        & $352 \times 352$ & PVTv2-B2 \\

        AINet \cite{velesaca2026ainet}
        & IEEE Access-26 & Journal & $352\times352$ & PVTv2-B2 \\
        \bottomrule
    \end{tabular}%
    \label{tab:networks_eval}
\end{table*}

\begin{table*}
    \centering
    \caption[Segmentation results on Camo-Birds]{%
    Segmentation results on Camo-Birds using the metrics defined in Section~\ref{sec:evalMetrics}. Arrows indicate whether higher ($\uparrow$) or lower ($\downarrow$) values are better.
    The best three distinct reported values in each metric are highlighted using cell background colours: \First{First}, \Second{Second}, and \Third{Third} respectively.}

    \begin{tabular}{cl*{7}{r}}
    \toprule
     & Technique
     & $S_\alpha \uparrow$
     & $F^{w}_\beta \uparrow$
     & $M \downarrow$
     & $E^{adp}_\phi \uparrow$
     & $E^{mean}_\phi \uparrow$
     & $F^{adp}_\beta \uparrow$
     & $F^{mean}_\beta \uparrow$ \\
     \midrule

\multirow{7}{*}{\rotatebox{90}{CNN-based}}
& BASNet
& 0.9209 & 0.8834 & 0.0206 & 0.9700 & 0.9640 & 0.8986 & 0.9015 \\

& SINet-V2
& 0.9459 & 0.9278 & 0.0145 & 0.9820 & 0.9777 & 0.9286 & 0.9323 \\

& BGNet
& 0.9447 & 0.9356 & 0.0126 & 0.9814 & 0.9757 & 0.9394 & 0.9369 \\

& C$^{2}$F-Net
& 0.9437 & 0.8787 & 0.0200 & 0.9832 & 0.9712 & 0.9253 & 0.9224 \\

& OCENet
& 0.9459 & 0.9244 & 0.0144 & 0.9804 & 0.9767 & 0.9230 & 0.9299 \\

& DGNet
& 0.9485 & 0.9321 & 0.0130 & 0.9858 & \third{0.9824} & 0.9334 & 0.9386 \\

& EAMNet
& 0.9500 & 0.9310 & 0.0135 & 0.9862 & 0.9813 & 0.9396 & 0.9403 \\

\midrule

\multirow{7}{*}{\rotatebox{90}{Transformer-based}}
& HitNet
& 0.9427 & 0.9359 & 0.0131 & 0.9852 & 0.9822 & 0.9408 & 0.9400 \\

& PCNet
& 0.9466 & 0.9369 & 0.0125 & \third{0.9863} & \second{0.9835} & 0.9378 & 0.9398 \\

& CTF-Net
& \second{0.9524}
& \third{0.9422}
& \second{0.0115}
& \second{0.9877}
& 0.9823
& \third{0.9424}
& 0.9416 \\

& ARNet
& \first{0.9530}
& \second{0.9440}
& 0.0122
& \first{0.9880}
& 0.9822
& \first{0.9548}
& \first{0.9534} \\

& CHNet
& \third{0.9517}
& 0.9391
& \third{0.0120}
& 0.9855
& 0.9816
& 0.9405
& \third{0.9432} \\

& ARNet-v2
& 0.9474 & 0.9304 & 0.0128 & 0.9831 & 0.9818 & 0.9183 & 0.9257 \\

& AINet
& 0.9481
& \first{0.9449}
& \first{0.0113}
& \first{0.9880}
& \first{0.9851}
& \second{0.9474}
& \second{0.9464} \\
    \bottomrule
    \end{tabular}%
    \label{tab:results_cod}
\end{table*}

\subsection{Evaluation Metrics}
\label{sec:evalMetrics}

Following common COD practice, we evaluate segmentation quality using seven metrics: structure measure $S_\alpha$ \cite{fan2017structure}; weighted F-measure $F^w_\beta$ \cite{margolin2014evaluate}; mean absolute error $M$; adaptive and mean enhanced-alignment measures, $E^{adp}_\phi$ and $E^{mean}_\phi$ \cite{fan2018enhanced}; and adaptive and mean F-measures, $F^{adp}_\beta$ and $F^{mean}_\beta$. Higher values indicate better performance for all metrics except $M$, for which lower values are better.

The structure measure $S_\alpha$ evaluates agreement between a predicted foreground map and its ground truth. It is distinct from the camouflage selection score $S^{cam}_\alpha$ introduced in Section~\ref{sec:score}.

Because these metrics capture complementary aspects of segmentation quality, we compare methods separately for each metric rather than assigning a single overall ranking.

\section{\uppercase{Results}}
\label{sec:exp}

\begin{figure*}[!h]
\setlength\tabcolsep{0.75pt}
\centering
\scalebox{1.0}{%
\begin{tabular}{ccccccc}

\rotatebox{90}{\scriptsize{RGB}}
&
\includegraphics[width=.16\textwidth,height=2.4cm]{results/rgb/018.Spotted_Catbird_Spotted_Catbird_0010_19436.jpg}
&
\includegraphics[width=.16\textwidth,height=2.4cm]{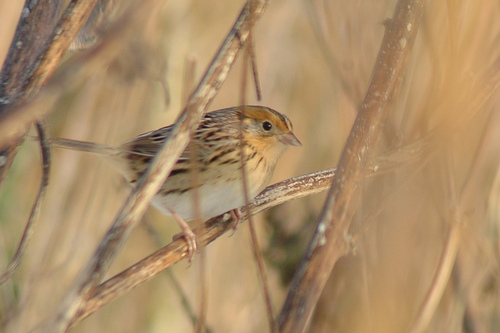}
&
\includegraphics[width=.16\textwidth,height=2.4cm]{results/rgb/032.Mangrove_Cuckoo_Mangrove_Cuckoo_0041_26370.jpg}
&
\includegraphics[width=.16\textwidth,height=2.4cm]{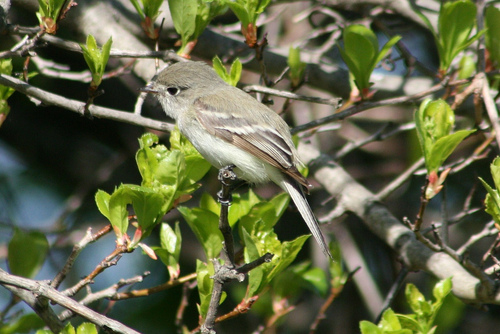}
&
\includegraphics[width=.16\textwidth,height=2.4cm]{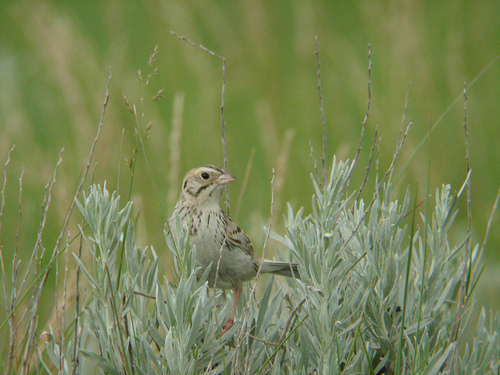}
&
\includegraphics[width=.16\textwidth,height=2.4cm]{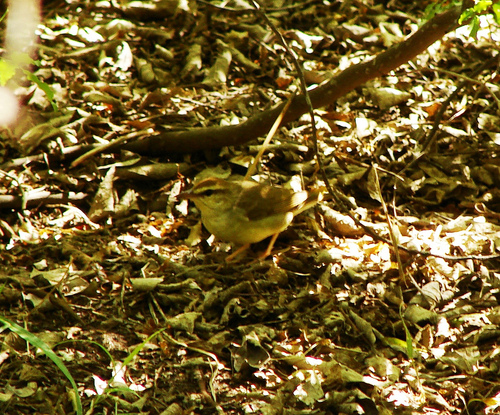}
\\

\rotatebox{90}{\scriptsize{GT}}
&
\includegraphics[width=.16\textwidth,height=2.4cm]{results/gt/018.Spotted_Catbird_Spotted_Catbird_0010_19436.png}
&
\includegraphics[width=.16\textwidth,height=2.4cm]{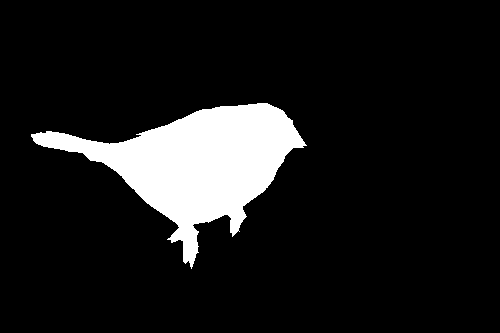}
&
\includegraphics[width=.16\textwidth,height=2.4cm]{results/gt/032.Mangrove_Cuckoo_Mangrove_Cuckoo_0041_26370.png}
&
\includegraphics[width=.16\textwidth,height=2.4cm]{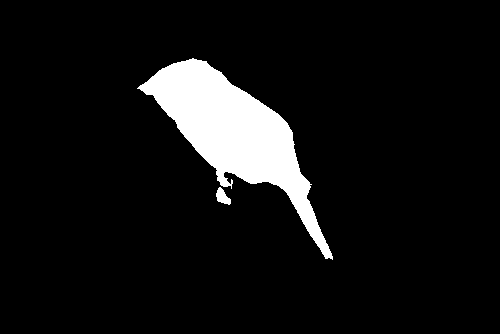}
&
\includegraphics[width=.16\textwidth,height=2.4cm]{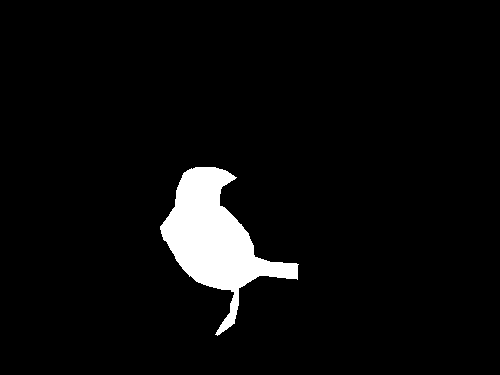}
&
\includegraphics[width=.16\textwidth,height=2.4cm]{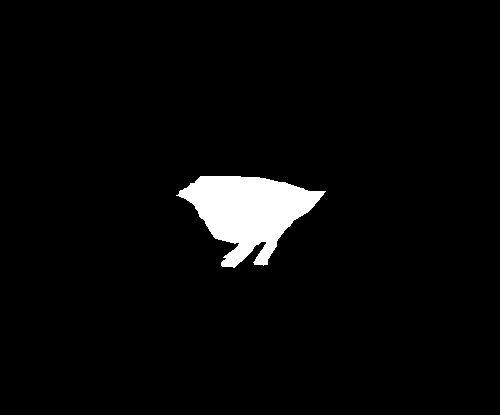}
\\

\rotatebox{90}{\scriptsize{AINet}}
&
\includegraphics[width=.16\textwidth,height=2.4cm]{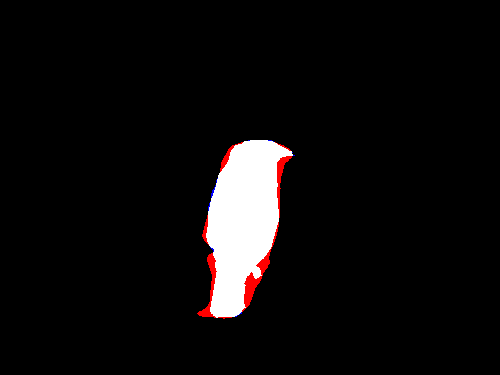}
&
\includegraphics[width=.16\textwidth,height=2.4cm]{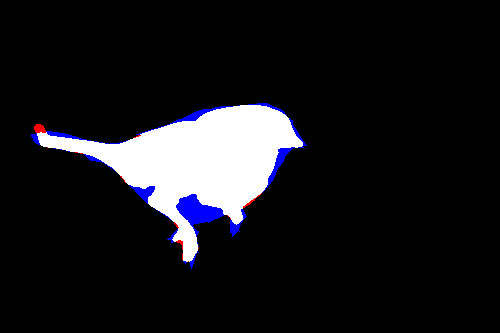}
&
\includegraphics[width=.16\textwidth,height=2.4cm]{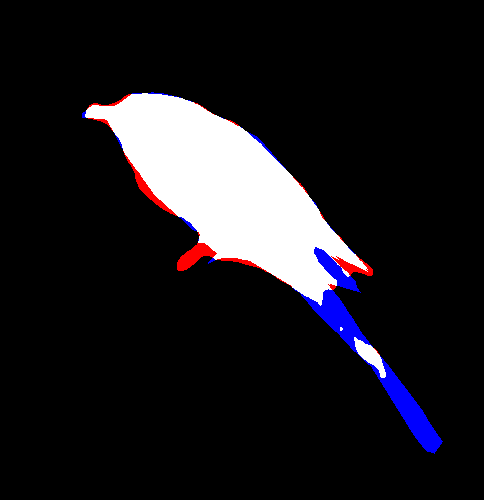}
&
\includegraphics[width=.16\textwidth,height=2.4cm]{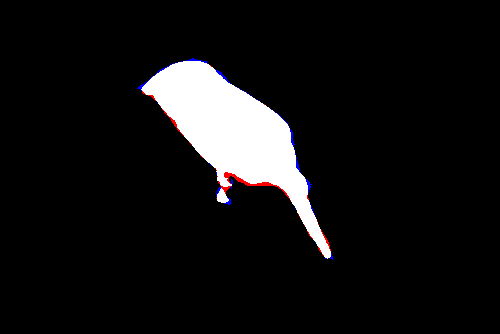}
&
\includegraphics[width=.16\textwidth,height=2.4cm]{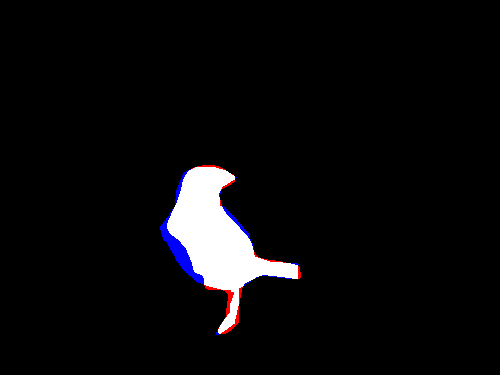}
&
\includegraphics[width=.16\textwidth,height=2.4cm]{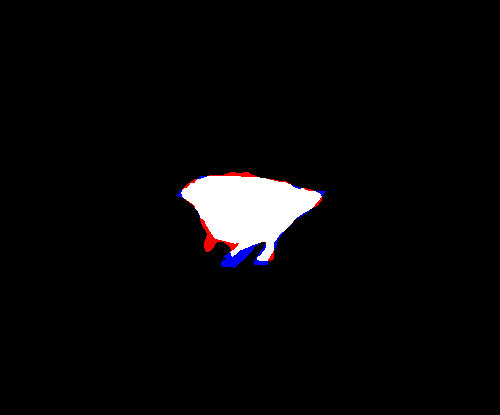}
\\

\rotatebox{90}{\scriptsize{CHNet}}
&
\includegraphics[width=.16\textwidth,height=2.4cm]{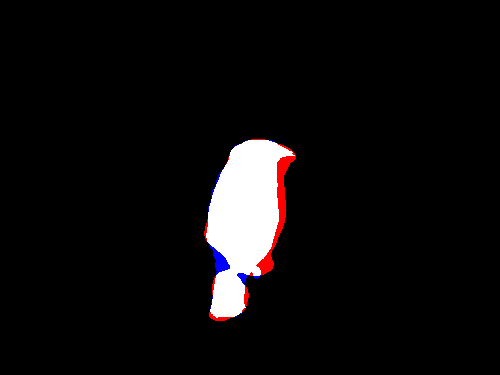}
&
\includegraphics[width=.16\textwidth,height=2.4cm]{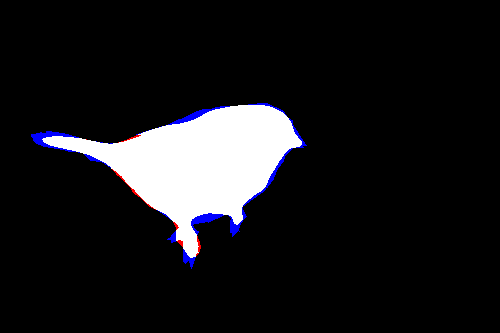}
&
\includegraphics[width=.16\textwidth,height=2.4cm]{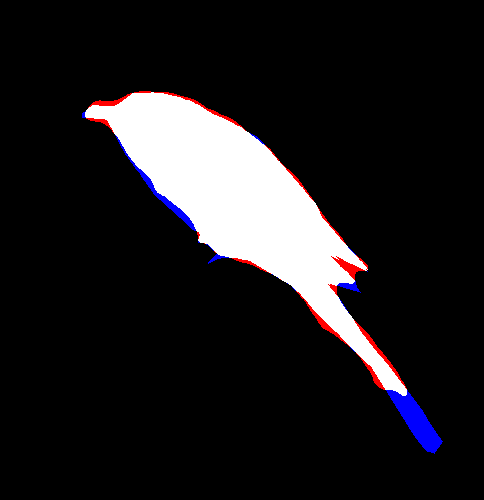}
&
\includegraphics[width=.16\textwidth,height=2.4cm]{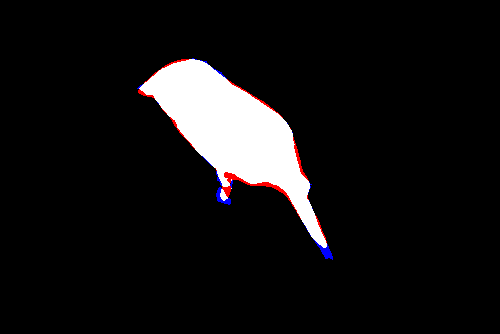}
&
\includegraphics[width=.16\textwidth,height=2.4cm]{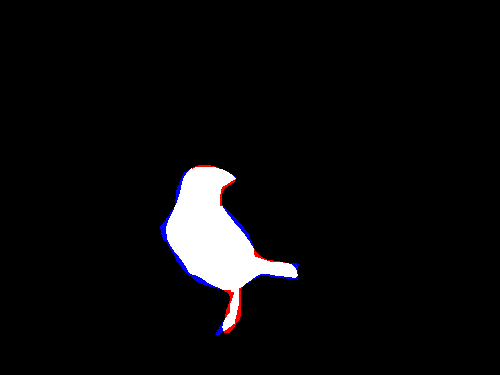}
&
\includegraphics[width=.16\textwidth,height=2.4cm]{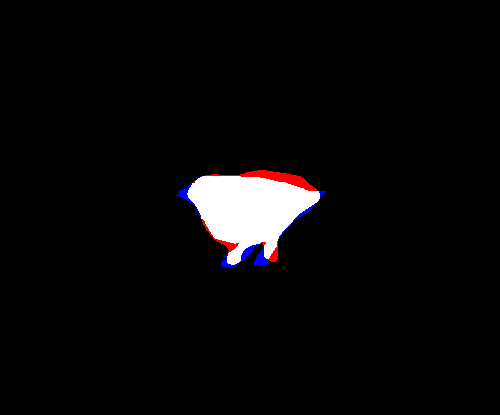}
\\

\rotatebox{90}{\scriptsize{ARNet}}
&
\includegraphics[width=.16\textwidth,height=2.4cm]{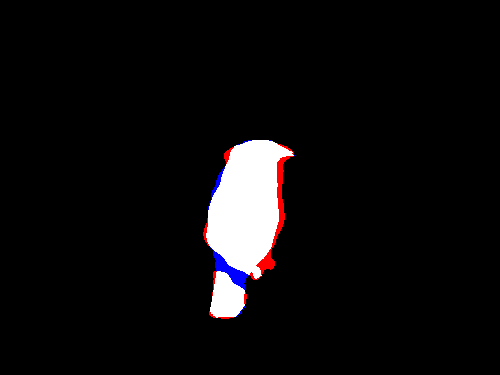}
&
\includegraphics[width=.16\textwidth,height=2.4cm]{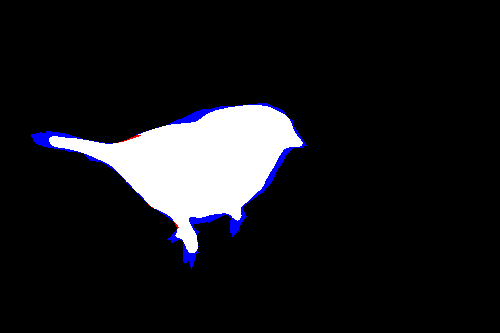}
&
\includegraphics[width=.16\textwidth,height=2.4cm]{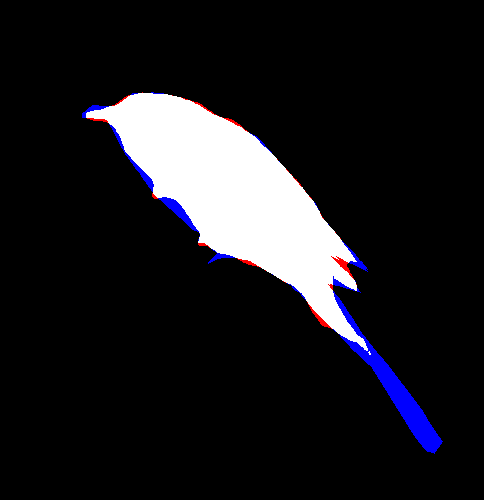}
&
\includegraphics[width=.16\textwidth,height=2.4cm]{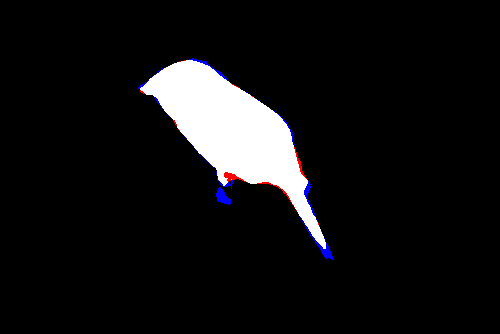}
&
\includegraphics[width=.16\textwidth,height=2.4cm]{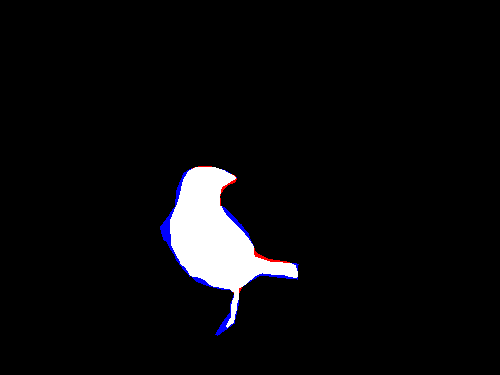}
&
\includegraphics[width=.16\textwidth,height=2.4cm]{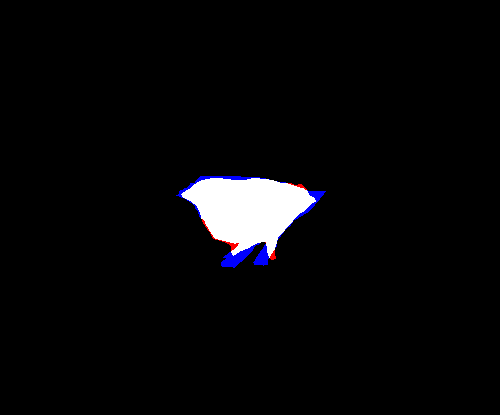}
\\

\rotatebox{90}{\scriptsize{CTF-Net}}
&
\includegraphics[width=.16\textwidth,height=2.4cm]{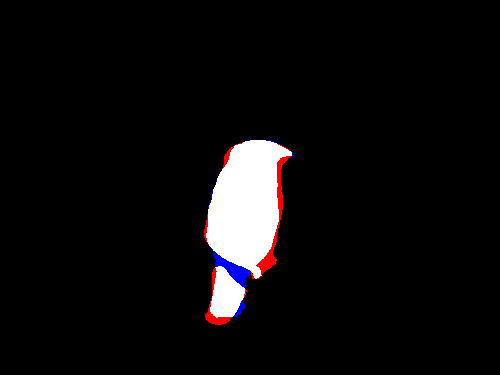}
&
\includegraphics[width=.16\textwidth,height=2.4cm]{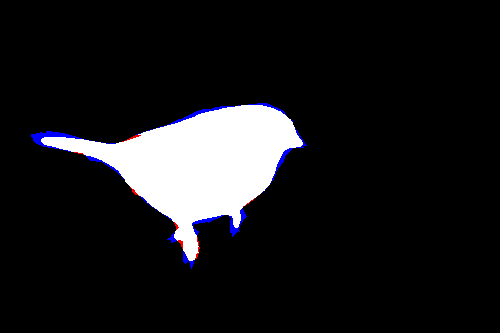}
&
\includegraphics[width=.16\textwidth,height=2.4cm]{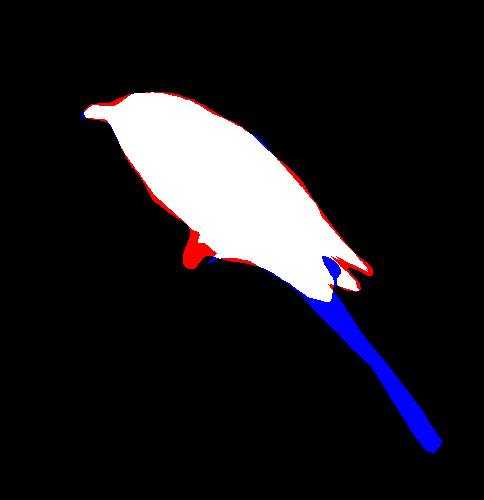}
&
\includegraphics[width=.16\textwidth,height=2.4cm]{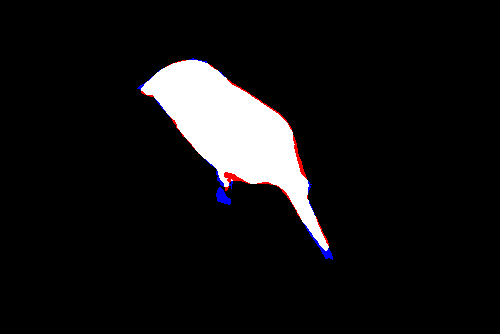}
&
\includegraphics[width=.16\textwidth,height=2.4cm]{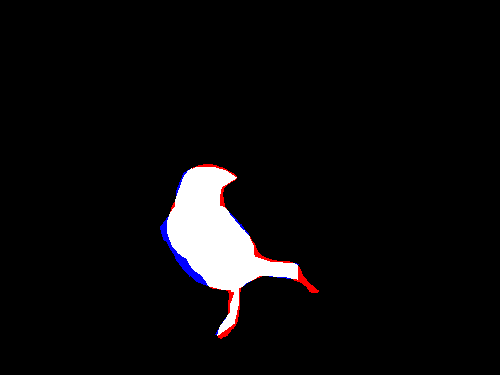}
&
\includegraphics[width=.16\textwidth,height=2.4cm]{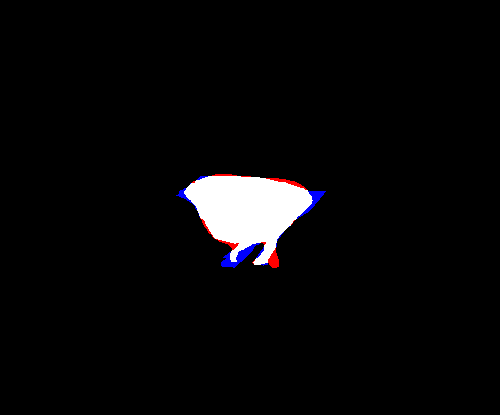}
\\

\rotatebox{90}{\scriptsize{PCNet}}
&
\includegraphics[width=.16\textwidth,height=2.4cm]{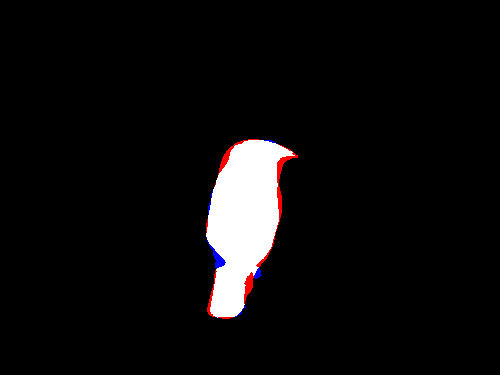}
&
\includegraphics[width=.16\textwidth,height=2.4cm]{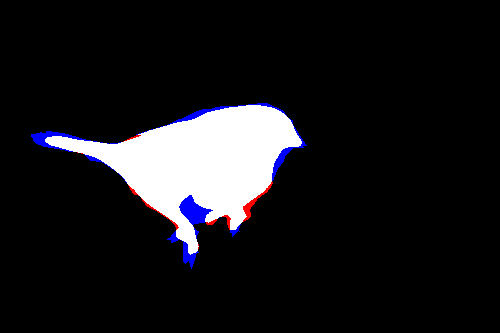}
&
\includegraphics[width=.16\textwidth,height=2.4cm]{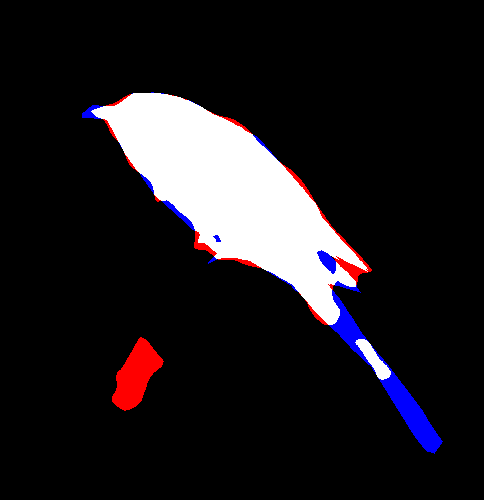}
&
\includegraphics[width=.16\textwidth,height=2.4cm]{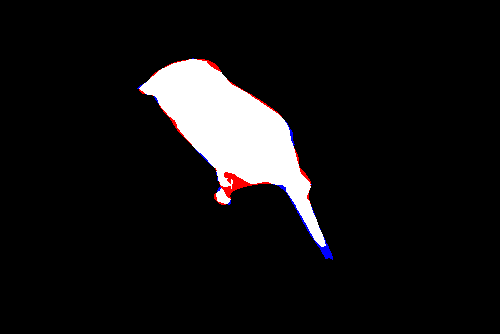}
&
\includegraphics[width=.16\textwidth,height=2.4cm]{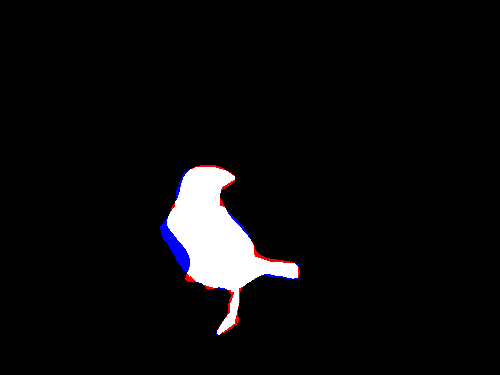}
&
\includegraphics[width=.16\textwidth,height=2.4cm]{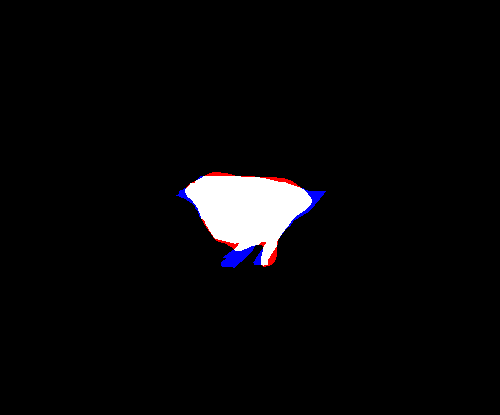}
\\

\rotatebox{90}{\scriptsize{DGNet}}
&
\includegraphics[width=.16\textwidth,height=2.4cm]{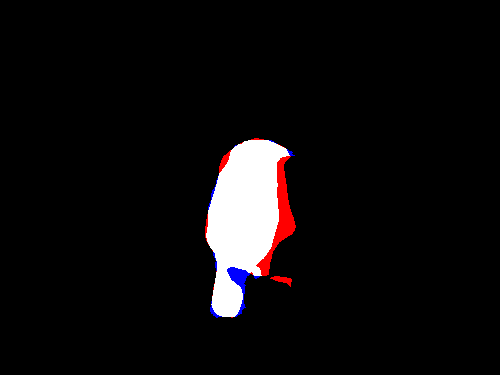}
&
\includegraphics[width=.16\textwidth,height=2.4cm]{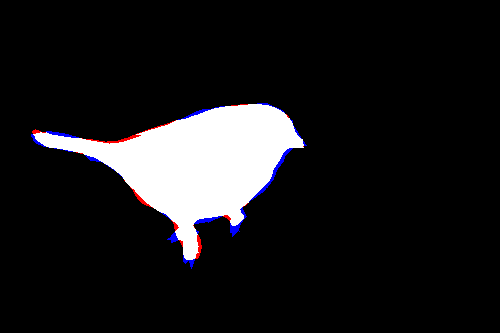}
&
\includegraphics[width=.16\textwidth,height=2.4cm]{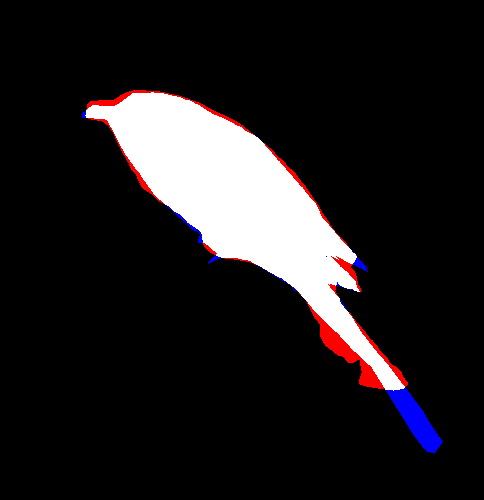}
&
\includegraphics[width=.16\textwidth,height=2.4cm]{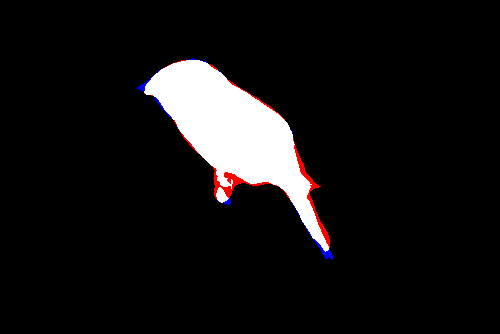}
&
\includegraphics[width=.16\textwidth,height=2.4cm]{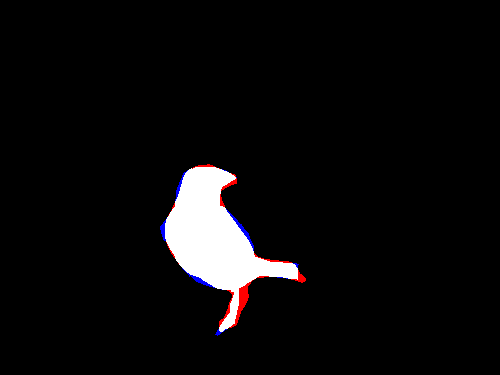}
&
\includegraphics[width=.16\textwidth,height=2.4cm]{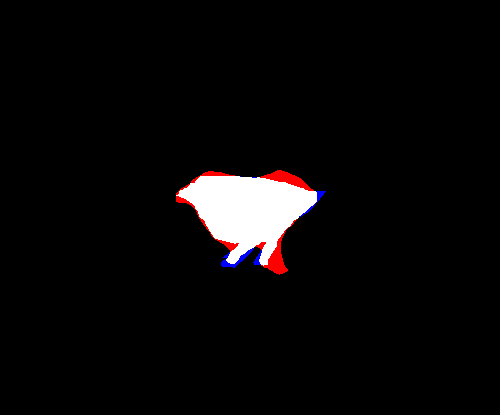}
\\

\end{tabular}%
}
\caption[Qualitative segmentation examples]{
Qualitative examples for six methods that achieve one of the three best distinct values in at least one evaluation metric. Rows show the RGB input, the ground-truth mask, and the predictions of AINet, CHNet, ARNet, CTF-Net, PCNet, and DGNet.
In prediction maps, white denotes correctly predicted foreground, red denotes false-positive pixels, and blue denotes false-negative pixels.
The examples illustrate segmentation behaviour and are not intended to represent the full test set.}

\label{fig:results}
\end{figure*}

\subsection{Quantitative Results}

Table~\ref{tab:results_cod} summarizes the quantitative results. Two main observations emerge from the comparison.

ARNet achieves the highest structure measure ($S_\alpha=0.9530$), adaptive F-measure (0.9548) and mean F-measure (0.9534). ARNet and AINet share the highest adaptive E-measure (0.9880). AINet achieves the highest weighted F-measure (0.9449), the lowest MAE (0.0113) and the highest mean E-measure (0.9851). CTF-Net ranks second in structure measure, MAE, and adaptive E-measure, and third in weighted and adaptive F-measure.
The top three distinct values are not limited to the Transformer-based group: DGNet, a CNN-based method, ranks third in mean E-measure (0.9824).

Within CNN-based methods, EAMNet achieves the highest structure measure, adaptive E-measure, adaptive F-measure, and mean F-measure. BGNet achieves the highest weighted F-measure and the lowest MAE, while DGNet leads in mean E-measure. Thus, no single CNN-based method leads all seven metrics. Across the full comparison, BASNet has the lowest structure measure (0.9209) and the highest MAE (0.0206), whereas C$^2$F-Net has the lowest weighted F-measure (0.8787).


\subsection{Qualitative Results}

To complement the aggregate metrics, Figure~\ref{fig:results} presents six Camo-Birds test images, their ground-truth masks, and predictions from AINet, CHNet, ARNet, CTF-Net, PCNet, and DGNet. Each of these methods achieves one of the three best distinct values in at least one metric in Table~\ref{tab:results_cod}. The examples cover different backgrounds, including bark, dry grass, foliage, and shaded branches, as well as different foreground sizes. They are illustrative rather than representative of all 107 test images. Predictions are displayed as error maps: white indicates correctly segmented foreground, red indicates false positives, and blue indicates false negatives.

In all six examples, the six methods recover the main body of the bird, consistent with their high structure measures ($S_\alpha > 0.94$) in Table~\ref{tab:results_cod}. Differences are concentrated in relatively small regions, helping to explain the close aggregate scores and the changes in ranking across metrics.

False negatives (blue regions) occur mainly on tail feathers, legs, toes, and beaks. These structures are thin or elongated and often have low contrast against nearby branches or ground. Omissions also occur where plumage resembles the surrounding texture, such as streaked breasts against dry grass or barred wings against bark. Although these regions occupy a small area, their omission can remove morphological cues relevant to downstream species identification, including tail length, leg colour, and bill shape.

False positives (red regions) are mostly associated with branches, twigs, leaves, and shadows touching the silhouette, where colour and texture resemble the plumage. In these cases, the predicted foreground extends into adjacent background structures rather than forming isolated regions far from the bird. This pattern suggests boundary ambiguity rather than a failure to locate the target.

AINet achieves the lowest MAE and the highest weighted F-measure, while the relative performance of the other methods depends on the metric considered. Nevertheless, none of the six methods avoids both types of error in the illustrated examples. Qualitative differences between methods are smaller than those between easier and more difficult images. These observations complement the quantitative comparison but are based on a small number of examples. A systematic analysis of errors by body part or camouflage score remains a direction for future work.
\section{\uppercase{Conclusions}}
\label{sec:conclu}
We introduced Camo-Birds, a bird-focused segmentation benchmark derived from CUB-200-2011 through an explicit camouflage-score threshold. The resulting dataset contains 1,062 images with pixel-level masks. An evaluation of fourteen segmentation methods using seven metrics shows that performance varies across evaluation criteria: ARNet achieves the highest structure measure, whereas AINet obtains the highest weighted F-measure and the lowest MAE. The qualitative analysis highlights remaining errors in thin structures and object boundaries despite high aggregate scores. The main contribution is the use of score-based curation to define a focused benchmark for camouflaged bird segmentation. Nevertheless, this selection procedure does not independently establish perceptual difficulty, and the reported results do not demonstrate generalisation to operational ecological monitoring. Future work should examine sensitivity to the selection threshold, the relationship between camouflage scores and segmentation errors, and transfer to independently acquired field images.

\section*{\uppercase{Acknowledgements}}
This work is supported in part by the Air Force Office of Scientific Research under Award FA9550-24-1-0206; in part by MICIU/AEI/10.13039/501100011033 and ERDF/EU under Grant PID2024-162815NB-I00 and Grant PID2021-128945NB-I00; in part by the ESPOL project ``Advancing Camouflaged Object Detection with a Cost-Effective Cross-Spectral Vision System (ACODCS)'' (CIDIS-003-2024); in part by the Generalitat de Catalunya CERCA Program to CVC’s general activities; and in part by the Departament de Recerca i Universitats from the Generalitat de Catalunya under Grant 2025SGR00713.

\bibliographystyle{apalike}
{\small
\bibliography{example}
}

\end{document}